\pdfoutput=1
\documentclass[sigconf]{acmart}
\usepackage{multirow}
\usepackage{pifont}
\newcommand{\takeaway}[1]{\par\noindent\textbf{$\triangleright$ \textit{Takeaway.}} #1}

\copyrightyear{2027}
\acmYear{2027}
\setcopyright{cc}
\setcctype{by}
\acmConference[KDD '27]{Proceedings of the 33rd ACM SIGKDD Conference on Knowledge Discovery and Data Mining V.1}{August 01--05, 2027}{San Jose, CA, USA}
\acmBooktitle{Proceedings of the 33rd ACM SIGKDD Conference on Knowledge Discovery and Data Mining V.1 (KDD '27), August 01--05, 2027, San Jose, CA, USA}
\acmDOI{10.1145/3862868.3871601}
\acmISBN{979-8-4007-3134-1/2027/08}

\ccsdesc[500]{Applied computing~Health informatics}
\ccsdesc[500]{Computing methodologies~Machine learning}
\ccsdesc[300]{Information systems~Data mining}

\title{Evidence-Constrained Latent Energy Decoding for Biomedical Hallucination Mitigation in Multimodal Large Language Models}

\author{Qiankun Li}
\affiliation{
  \institution{Imperial Global Singapore, Imperial College London}
  \city{Singapore}
  \country{Singapore}}
\email{q.li2@imperial.ac.uk}

\author{Rui Hao}
\affiliation{
  \institution{School of Artificial Intelligence and Automation, Huazhong University of Science and Technology}
  \city{Wuhan}
  \country{China}}
\email{ruihao@hust.edu.cn}

\author{Weizhi Liu}
\affiliation{%
  \institution{West China School of Medicine, Sichuan University}
  \city{Chengdu}
  \state{Sichuan}
  \country{China}
}
\email{weizhi\_L\_sportsmed@163.com}

\author{Feng He}
\affiliation{%
  \institution{School of Life Sciences and Medicine, University of Science and Technology of China}
  \city{Hefei}
  \country{China}}
\email{hefengcs@gmail.com}

\author{Zengxiang Li}
\correspondingauthor
\affiliation{%
  \institution{SingHealth Duke-NUS Artificial Intelligence in Medicine Institute}
  \city{Singapore}
  \country{Singapore}}
\email{Shawn.li.zx@singhealth.com.sg}

\author{Viktor Schlegel}
\correspondingauthor
\affiliation{
  \institution{Imperial Global Singapore, Imperial College London}
  \city{Singapore}
  \country{Singapore}}
\email{v.schlegel@imperial.ac.uk}

\begin{document}

\begin{abstract}
Multimodal large language models (MLLMs) are becoming general interfaces for biomedical image-language reasoning, but their clinical utility is limited by hallucinations that are fluent yet unsupported by image evidence. In healthcare settings, such errors can break the evidence chain behind anatomy recognition, measurement reasoning, finding interpretation, and report generation. We propose \textbf{Evidence-Constrained Latent Energy Decoding (ECLED)}, a training-free hallucination mitigation framework for biomedical MLLMs. ECLED constructs a sample-specific evidence state from anatomical regions, question semantics, visual perturbations, and model feedback. It then represents each candidate answer or report as a latent energy state and infers a mediator responsibility posterior that adaptively weighs visual evidence, semantic grounding, consistency, and uncertainty. The final output is selected by posterior-energy minimization, allowing evidence sources to contribute according to their reliability for the current sample. We evaluate ECLED on four closed-ended medical visual question answering (VQA) datasets, SLAKE, VQA-RAD, IU-Xray, and MIMIC-CXR, and on open-ended MIMIC-CXR report generation across three representative MLLMs (LLaVA-Med, Qwen3-VL, and InternVL3.5). On VQA, ECLED improves average accuracy over the original MLLMs from 62.0\% to 68.1\%, 72.6\% to 79.0\%, and 79.6\% to 82.8\%, respectively. For report generation, ECLED reduces CHAIR from 19.7 to 11.5, 12.8 to 11.0, and 9.8 to 8.5, while maintaining strong clinical evidence alignment. These results demonstrate ECLED as an effective evidence-governed decoding paradigm for trustworthy biomedical MLLMs.
\end{abstract}

\keywords{Biomedical hallucination mitigation, multimodal large language models, latent energy decoding, evidence grounding}

\maketitle

\newcommand\kddavailabilityurl{https://doi.org/10.5281/zenodo.25457021}
\ifdefempty{\kddavailabilityurl}{}{
\begingroup\small\noindent\raggedright\textbf{Resource Availability:}\\
The source code of this paper has been made publicly available at \url{\kddavailabilityurl} (and on GitHub at \url{https://github.com/qklee-lz/ECLED}).
\endgroup
}

\begin{figure}[t]
    \centering
    \includegraphics[
        width=\columnwidth,
        pagebox=cropbox,
        clip
    ]{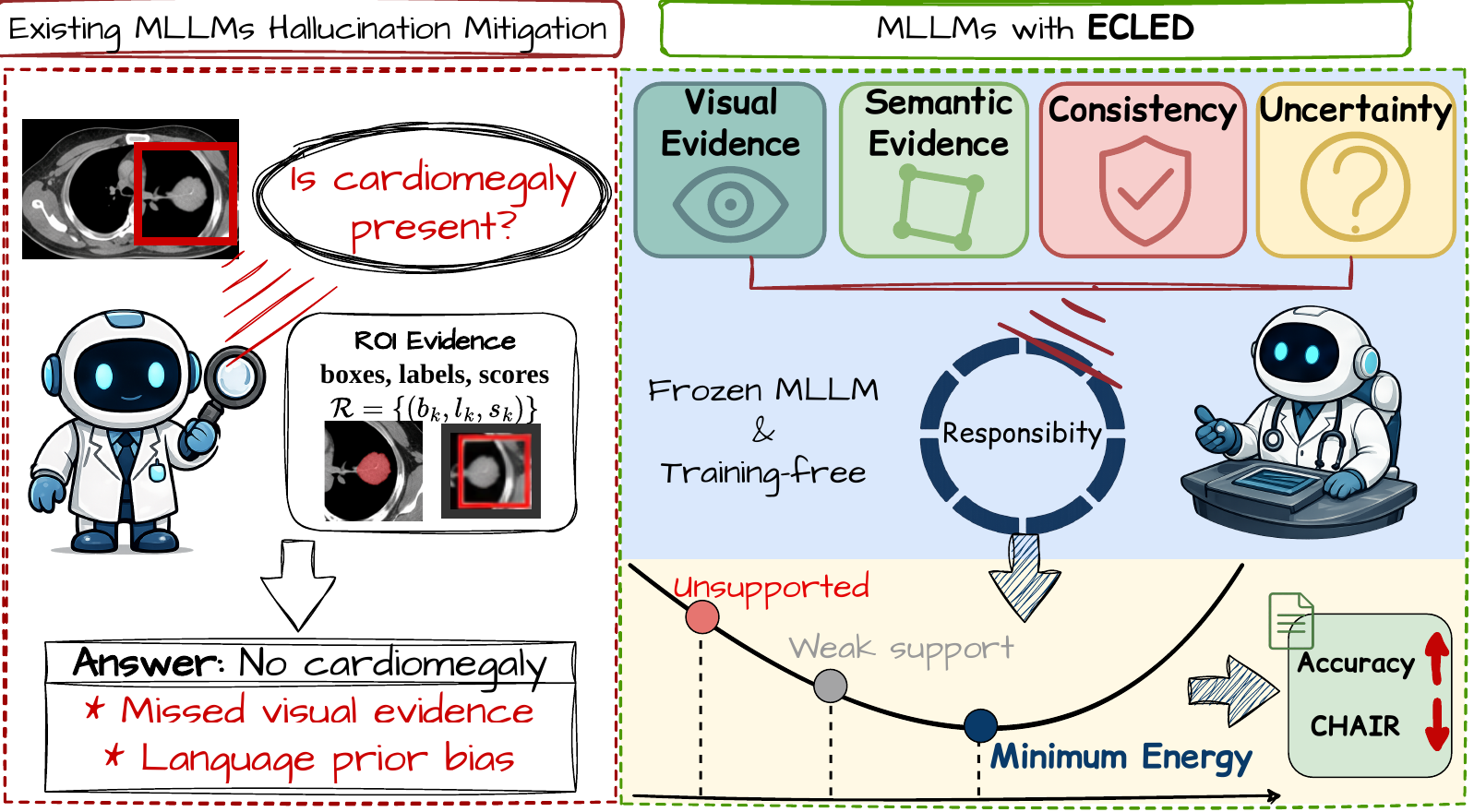}
    \caption{Evidence-constrained latent energy decoding helps MLLMs ground responses in biomedical image evidence and suppress unsupported findings.}
    \Description{Teaser illustration comparing standard MLLM decoding with Evidence-Constrained Latent Energy Decoding (ECLED), showing how ECLED replaces predefined routing with sample-specific latent responsibility allocation over visual, semantic, consistency, and uncertainty evidence.}
    \label{fig:ecled_teaser}
\end{figure}

\section{Introduction}
\label{sec:introduction}

Biomedical science is entering a stage where multimodal foundation models are no longer used only as task-specific predictors, but as general interfaces for observing, querying, and synthesizing scientific evidence~\cite{li2026unleashing, mao2026granulon}. In AI for health, this shift is especially consequential: medical images, reports, clinical concepts, and domain knowledge must be interpreted under strict evidence constraints~\cite{hao2026synergistic}. Foundation models promise flexible task specification and cross-modal interaction~\cite{li2026unleashing, zhang2024challenges}. In radiology and biomedicine, LLaVA-Med and RadFM show the value of visual instruction tuning and large-scale image-text pretraining~\cite{li2023llavamed,wu2025radfm,chen2024chexagent}. Recent general-purpose MLLMs, such as Qwen3-VL and InternVL3.5, further improve visual perception and instruction following~\cite{bai2025qwen3vl,wang2025internvl35}. These models can answer anatomy questions, compare findings, and generate report-style descriptions, suggesting a path toward interactive biomedical reasoning. The same capability also raises a sharper scientific requirement: every generated clinical claim should remain traceable to image-grounded and semantically valid evidence.

Hallucination is thus a core trustworthy-AI challenge for biomedical science, not merely a response-quality defect~\cite{he2026hive, asgari2025framework}. A model may name the wrong anatomical structure, infer a finding outside the visible region, report an unsupported measurement, or preserve a plausible disease prior after the visual evidence disappears~\cite{hao2026synergistic}. In clinical and scientific settings, such errors can distort the evidence chain that supports diagnosis, cohort analysis, report generation, and downstream biomedical decision-making~\cite{hatem2023call}. Benchmarks and analyses have started to characterize this failure mode from complementary angles~\cite{chang2025medheval}. CARES evaluates trustworthiness in medical vision-language models~\cite{xia2024cares}, while MedVH and medical hallucination studies examine hallucination severity in clinical contexts~\cite{gu2025medvh,chen2024medicalhallucinations}. FactCheXcker focuses on measurement hallucinations in chest X-ray reports~\cite{heiman2025factchexcker}, and MedHEval evaluates hallucination mitigation across closed- and open-ended settings~\cite{chang2025medheval}. These studies suggest that medical hallucination is often an evidence-allocation problem: the model must decide whether a candidate answer should be supported by local visual regions, anatomical text evidence, semantic consistency, or uncertainty in the model state.

Training-free mitigation is a practical response because it can be applied to deployed MLLMs without additional data construction or parameter updates~\cite{lu2025mitigating}. Existing methods adjust decoding through visual perturbation and instruction contrast~\cite{leng2024vcd,wang2024instructioncontrastivedecoding}, layer contrast~\cite{chuang2023dola}, or attention and image-token calibration~\cite{huang2024opera,liu2025pai}. Other work grounds generation with visual information or dynamic contrastive signals~\cite{favero2024m3id,suo2025octopus}. These methods have advanced hallucination mitigation, but most of them treat evidence as a global correction signal. In medical image-language reasoning, the corrective signal is asymmetric. Text-side anatomical evidence helps when the error is caused by semantic ambiguity or clinical prior bias; visual-side regional intervention helps when the error is caused by insufficient grounding; direct joint intervention can introduce competition between the two. Prior evidence-governance variants expose this asymmetry through text-side, vision-side, joint, and routing strategies~\cite{hao2026synergistic}. Routing improves stability, but it still commits each sample to a predefined intervention choice.

The key question is therefore not \emph{which intervention should be selected}, but \emph{how much responsibility each evidence source should take for the current candidate}. In this paper, we propose \textbf{Evidence-Constrained Latent Energy Decoding (ECLED)}, a training-free inference framework that transforms medical hallucination mitigation into posterior-energy minimization. As illustrated in Figure~\ref{fig:ecled_teaser}, ECLED replaces predefined intervention routing with continuous, sample-specific responsibility allocation over visual evidence, semantic grounding, consistency, and uncertainty. ECLED first builds a \textbf{sample-specific evidence state} from the image, question, anatomical regions, and model feedback. It then constructs a \textbf{candidate energy fiber} that gathers decoder likelihood, visual counterfactual evidence, semantic evidence, consistency, and uncertainty into a unified reliability profile. Finally, ECLED infers a \textbf{latent responsibility posterior} over these mediators and selects the answer or report with the minimum posterior energy. This design preserves the useful evidence asymmetry observed in prior strategies while replacing predefined routing with continuous sample-level inference. Under the same experimental protocol, ECLED raises closed-ended average accuracy over the original MLLMs from \textbf{62.0\%} to \textbf{68.1\%}, \textbf{72.6\%} to \textbf{79.0\%}, and \textbf{79.6\%} to \textbf{82.8\%} on LLaVA-Med, Qwen3-VL, and InternVL3.5, respectively, while reducing open-ended CHAIR from \textbf{19.7} to \textbf{11.5}, \textbf{12.8} to \textbf{11.0}, and \textbf{9.8} to \textbf{8.5}. 
The contributions of this paper are summarized as follows.
\begin{itemize}
    \item[\ding{182}] \textbf{Biomedical MLLM Hallucination Mitigation}: We propose ECLED, a training-free paradigm that mitigates hallucinations in biomedical MLLMs through latent evidence-mediated inference, aligning clinical claims with anatomical, semantic, and uncertainty-aware support.
    \item[\ding{183}] \textbf{Latent Energy State}: We design a candidate-level energy state that unifies decoder confidence, visual counterfactual evidence, semantic grounding, consistency, and uncertainty as a reliability profile.
    \item[\ding{184}] \textbf{Mediator Responsibility Posterior}: We infer continuous responsibilities over latent mediators to coordinate visual, semantic, consistency, and uncertainty evidence without predefined rules.
    \item[\ding{185}] \textbf{SOTA Medical Evaluation}: ECLED achieves state-of-the-art results across four datasets covering anatomy, measurement, symptom, radiology-feature reasoning, and report generation, with lower hallucination and stronger clinical evidence alignment.
\end{itemize}

\section{Related Work}
\label{sec:related_work}

\noindent\textbf{\textit{Medical MLLMs and hallucination evaluation.}}
Medical MLLMs are moving from task-specific perception toward general clinical image-language reasoning. LLaVA-Med~\cite{li2023llavamed} shows the value of biomedical visual instruction tuning, while RadFM~\cite{wu2025radfm} explores radiology-scale foundation modeling. Strong general MLLMs, including Qwen3-VL~\cite{bai2025qwen3vl} and InternVL3.5~\cite{wang2025internvl35}, further raise the ceiling of visual perception and instruction following. Yet reliability has not scaled at the same pace. CARES~\cite{xia2024cares} evaluates trustworthiness of medical vision-language models, MedVH~\cite{gu2025medvh} focuses on medical visual hallucination, FactCheXcker~\cite{heiman2025factchexcker} targets measurement hallucinations in chest X-ray reports, and MedHEval~\cite{chang2025medheval} decomposes medical hallucination into visual misinterpretation, knowledge deficiency, and context misalignment. These works suggest that medical hallucination is less a single error type than an evidence-use failure across perception, clinical semantics, and generation.

\begin{figure*}[t]
\centering
\includegraphics[width=\textwidth]{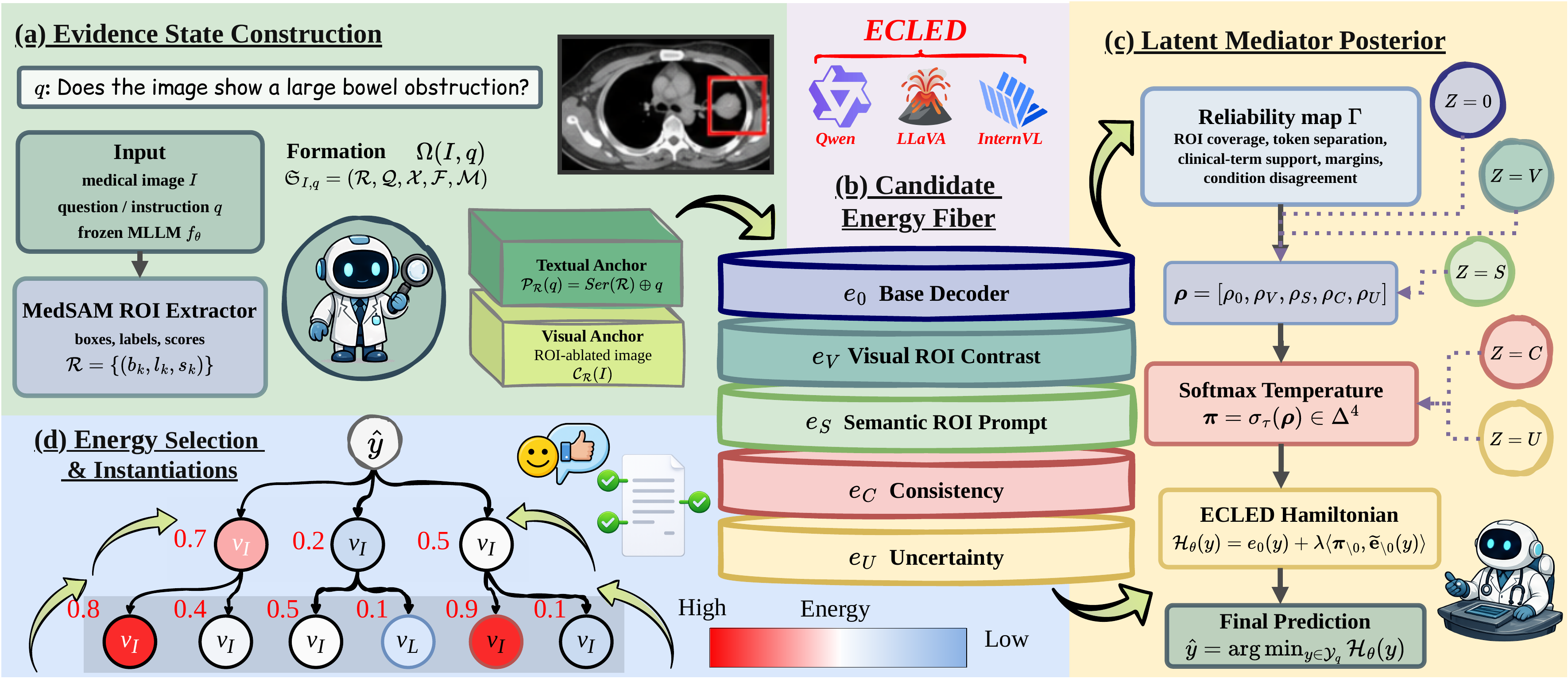}
\Description{Overview diagram of ECLED, showing evidence-state construction, candidate energy fibers, latent mediator posterior inference, and final energy-based output selection.}

\caption{Overview of Evidence-Constrained Latent Energy Decoding (ECLED) for biomedical hallucination mitigation. The framework constructs a sample-specific evidence state, evaluates candidates through a latent energy fiber, infers mediator responsibilities, and selects outputs by posterior-energy minimization.}
\label{fig:method_overview}
\end{figure*}

\noindent\textbf{\textit{Training-free hallucination mitigation.}}
A complementary line of work mitigates hallucination without updating model weights. VCD~\cite{leng2024vcd} contrasts original and visually perturbed image conditions; DoLa~\cite{chuang2023dola} contrasts layer-wise logits; OPERA~\cite{huang2024opera} penalizes over-trusted tokens; PAI~\cite{liu2025pai}, DAMRO~\cite{gong2024damro}, AVISC~\cite{woo2024avisc}, and M3ID~\cite{favero2024m3id} regulate attention, image-token use, or visual grounding during decoding. Recent dynamic decoding work such as Octopus~\cite{suo2025octopus} further recognizes that hallucination sources can vary across samples and decoding states. These methods establish inference-time mitigation as a practical paradigm, but most signals remain global, statistical, or object-centric. Medical grounding methods instead exploit regional evidence, where anatomical ROIs can be extracted as verifiable anchors~\cite{ma2024medsam} and used to guide text-side or vision-side interventions~\cite{hao2026synergistic}. This line reveals a useful asymmetry: semantic corrections often benefit from textual regional evidence, whereas anatomy and localization benefit from visual regional intervention. In this direction, a natural next question is how to preserve such evidence asymmetry without committing to a predefined intervention choice. Our ECLED addresses this question through posterior inference over latent evidence mediators.

\section{Method}
\label{sec:method}

Medical hallucinations often arise from two complementary failures: the model may overlook the visual region that grounds the answer, or it may follow a strong language prior even when the image evidence is weak. Prior evidence-governance variants therefore inject ROI evidence from the text side, intervene on the visual side, combine both signals, or route among them by question type~\cite{hao2026synergistic}. These designs reveal an important asymmetry: textual evidence is useful for semantic and finding-level corrections, whereas visual counterfactual evidence is useful for anatomy and localization. However, direct joint use can make the two signals compete, and discrete routing depends on predefined task rules.

We present \textbf{Evidence-Constrained Latent Energy Decoding (ECLED)}, shown in Figure~\ref{fig:method_overview}, a training-free inference framework that casts mitigation as posterior-energy minimization over candidate outputs. ECLED builds a sample-specific evidence state and infers continuous responsibilities over latent evidence mediators, so textual, visual, consistency, and uncertainty evidence contribute according to their current reliability rather than a predefined intervention choice.

\subsection{Evidence State and Inference Skeleton}
\label{subsec:evidence_state}

Let $I$ be a medical image, $q$ a question or report-generation instruction, and $f_{\theta}$ a frozen MLLM. For closed-ended VQA, the feasible set is $\mathcal{Y}_q=\{y_1,\ldots,y_C\}$; for report generation, $\mathcal{Y}_q$ is a compact pool of reports produced under evidence-preserving decoding conditions. ECLED first constructs an evidence state
$\mathfrak{S}_{I,q}=\Omega(I,q)=(\mathcal{R},\mathcal{Q},\mathcal{X},\mathcal{F},\mathcal{M})$, where $\mathcal{R}=\{(b_k,l_k,s_k)\}_{k=1}^{K}$ stores ROI boxes, labels, and scores; $\mathcal{Q}$ stores prompt conditions; $\mathcal{X}$ stores image conditions; $\mathcal{F}$ stores model-state feedback; and $\mathcal{M}$ stores weak metadata. The operator $\Omega$ is deterministic for a fixed sample and does not access the ground-truth answer. In our implementation, ROI construction is strictly question-independent: SLAKE uses its official anatomical boxes, masks, and labels, while on VQA-RAD, IU-Xray, and MIMIC-CXR coarse boxes and anatomical labels are proposed by Qwen2.5-VL-3B and refined into tight boxes via prompt-driven MedSAM segmentation~\cite{ma2024medsam}. The textual evidence is obtained only by serializing the resulting ROI labels, boxes, and scores, without accessing QA ground truth or reference reports.

Two anchors instantiate the evidence state: $\mathcal{P}_{\mathcal{R}}(q)=\mathrm{Ser}(\mathcal{R})\oplus q$ injects serialized anatomical evidence, and $\mathcal{C}_{\mathcal{R}}(I)=(1-M_{\mathcal{R}})\odot I+M_{\mathcal{R}}\odot c$ creates an ROI-ablated counterfactual image, where $M_k$ is the mask induced by box $b_k$, $M_{\mathcal{R}}=\mathbb{I}(\sum_kM_k>0)$, and $c$ is a neutral fill value. We use $\mathcal{Q}=\{q,\mathcal{P}_{\mathcal{R}}(q),\mathcal{P}_{\mathcal{R}}^{-}(q)\}$ and $\mathcal{X}=\{I,\mathcal{C}_{\mathcal{R}}(I)\}$ to probe visual dependence, semantic support, and uncertainty, where $\mathcal{P}_{\mathcal{R}}^{-}(q)$ denotes an evidence-attenuated prompt used only for reliability estimation.

The ECLED inference skeleton is
\begin{equation}
\begin{gathered}
(y,\mathfrak{S}_{I,q})
\xrightarrow{\;\mathcal{E}_{\theta}\;}
\mathbf{e}_y
\xrightarrow{\;\Gamma\;}
\boldsymbol{\rho}
\xrightarrow{\;\sigma_{\tau}\;}
\boldsymbol{\pi}\in\Delta^{4},
\\[-0.2em]
\hat{y}=\arg\min_{y\in\mathcal{Y}_q}
\mathcal{H}_{\theta}(y\mid I,q,\mathfrak{S}_{I,q}).
\end{gathered}
\label{eq:ecled_pipeline}
\end{equation}
Here $\mathbf{e}_y$ is a candidate energy fiber, $\boldsymbol{\rho}$ is the reliability vector, $\boldsymbol{\pi}$ is the latent responsibility posterior, and $\mathcal{H}_{\theta}$ is the final ECLED energy.

\subsection{Candidate Energy Fiber}
\label{subsec:energy_fiber}

For each candidate $y$, ECLED constructs a five-dimensional energy fiber
\begin{equation}
\mathbf{e}_y
=\mathcal{E}_{\theta}(y;\mathfrak{S}_{I,q})
=\big[e_{0}(y),e_{V}(y),e_{S}(y),e_{C}(y),e_{U}(y)\big]^{\top}
\in\mathbb{R}^{5}.
\label{eq:energy_fiber}
\end{equation}
where $0,V,S,C,U$ denote base decoder, visual evidence, semantic evidence, consistency, and uncertainty, respectively. Lower energy means stronger support.

The first three components are likelihood-derived evidence terms:
\begin{equation}
\begin{aligned}
e_{0}(y)
&=\ell_{\theta}(y\mid I,q)
=-\frac{1}{|y|}\sum_{t=1}^{|y|}\log p_{\theta}(y_t\mid y_{<t},I,q),\\
e_{V}(y)
&=\ell_{\theta}\!\big(y\mid I,\mathcal{P}_{\mathcal{R}}(q)\big)
-\ell_{\theta}\!\big(y\mid \mathcal{C}_{\mathcal{R}}(I),\mathcal{P}_{\mathcal{R}}(q)\big),\\
e_{S}(y)
&=\ell_{\theta}\!\big(y\mid I,\mathcal{P}_{\mathcal{R}}(q)\big)
-\ell_{\theta}(y\mid I,q).
\end{aligned}
\label{eq:likelihood_energy_terms}
\end{equation}
Here $e_V$ compares ROI-preserved and ROI-ablated conditions, while $e_S$ asks whether anatomical evidence improves the candidate. The remaining components encode symbolic compatibility and evidence instability:
\begin{equation}
\begin{aligned}
e_{C}(y)
&=\underbrace{\psi_{\mathrm{ctr}}(y,q,\mathcal{R},\mathcal{M})}_{\text{contradiction}}
-\underbrace{\psi_{\mathrm{sup}}(y,q,\mathcal{R},\mathcal{M})}_{\text{evidence support}},\\
e_{U}(y)
&=\underbrace{\eta_{\mathrm{mar}}(\mathcal{Y}_q)}_{\text{candidate margin}}
+\underbrace{\eta_{\mathrm{dis}}(y;\mathcal{Q},\mathcal{X})}_{\text{condition disagreement}}
+\underbrace{\eta_{\mathrm{st}}(y;\mathcal{F})}_{\text{model-state feedback}}.
\end{aligned}
\label{eq:compatibility_uncertainty_terms}
\end{equation}
The consistency term rewards alignment with ROI labels, queried anatomy, modality, and option semantics, while the uncertainty term increases when the model is overconfident under weak or unstable evidence.

\subsection{Latent Mediator Posterior}
\label{subsec:mediator_posterior}

The five energy coordinates are not equally reliable for every sample. ECLED introduces a latent mediator $Z\in\mathcal{Z}=\{0,V,S,C,U\}$ and infers $\boldsymbol{\pi}=p(Z\mid I,q,\mathfrak{S}_{I,q})\in\Delta^{4}$ through
\begin{equation}
\begin{aligned}
\boldsymbol{\rho}
&=\Gamma(\mathfrak{S}_{I,q},\{\mathbf{e}_y:y\in\mathcal{Y}_q\})
=\left[\rho_{0},\rho_{V},\rho_{S},\rho_{C},\rho_{U}\right],\\
\pi_z
&=\sigma_{\tau}(\boldsymbol{\rho})_z
=\frac{\exp(\rho_z/\tau)}{\sum_{z'\in\mathcal{Z}}\exp(\rho_{z'}/\tau)},\quad \tau>0.
\end{aligned}
\label{eq:posterior_responsibility_fancy}
\end{equation}
The coordinates of $\boldsymbol\rho$ have explicit evidence meanings: ROI coverage and visual-token separation for $\rho_V$, label and clinical-term support for $\rho_S$, entity-option compatibility for $\rho_C$, margin and disagreement for $\rho_U$, and base likelihood separation for $\rho_0$. Dataset descriptors and model-state cues enter only through $\Gamma$ as weak reliability cues.

Before aggregation, each non-base coordinate is normalized within $\mathcal{Y}_q$ as $\widetilde{e}_{z}(y)=(e_z(y)-\mu_z)/(\sigma_z+\epsilon)$, where $\mu_z$ and $\sigma_z$ are the candidate mean and standard deviation, and $\epsilon>0$ is a numerical stabilizer. The final ECLED energy is
\begin{equation}
\boxed{
\mathcal{H}_{\theta}(y\mid I,q,\mathfrak{S})
=\underbrace{e_{0}(y)}_{\text{decoder prior}}
+\lambda\,
\underbrace{\left\langle
\boldsymbol{\pi}_{\setminus 0},
\widetilde{\mathbf{e}}_{\setminus 0}(y)
\right\rangle}_{\text{latent evidence posterior}}
}
\label{eq:ecled_hamiltonian}
\end{equation}
where $\lambda$ controls the evidence strength, $\boldsymbol{\pi}_{\setminus 0}=[\pi_V,\pi_S,\pi_C,\pi_U]$, and $\widetilde{\mathbf{e}}_{\setminus 0}=[\widetilde e_V,\widetilde e_S,\widetilde e_C,\widetilde e_U]$. Eq.~\ref{eq:ecled_hamiltonian} is the main object of ECLED: hallucination mitigation becomes energy minimization under a reliability geometry, while all model weights remain frozen.

\subsection{Closed-Ended and Open-Ended Instantiations}
\label{subsec:ecled_instantiations}

\noindent\textbf{Closed-ended VQA.}
For closed-ended questions, ECLED solves $\hat{y}_{\mathrm{VQA}}=\Pi_{\mathrm{fmt}}[\arg\min_{y\in\mathcal{Y}_q}\mathcal{H}_{\theta}(y\mid I,q,\mathfrak{S}_{I,q})]$, where $\Pi_{\mathrm{fmt}}$ maps the selected candidate to Yes/No or option labels. Each prediction stores $\mathcal{Y}_q$, $\mathbf e_y$, $\boldsymbol\rho$, $\boldsymbol\pi$, and $\hat y_{\mathrm{VQA}}$.

\noindent\textbf{Open-ended report generation.}
For reports, ECLED builds a small lattice $\mathcal{Y}_{\mathrm{rep}}=\{y^{(0)},y^{(S)},y^{(V)},y^{(C)}\}$ from the same frozen MLLM under base, semantic, visual, and combined evidence-preserving conditions. A concept-state extractor $\chi(\cdot)$ maps each report to positive findings, negative findings, anatomical terms, and uncertainty phrases. The report energy is
\begin{equation}
\begin{aligned}
\boldsymbol{\varphi}(y)
&=\big[\varphi_{\mathrm{lm}}(y),\varphi_{\mathrm{vis}}(\chi(y)),\varphi_{\mathrm{sem}}(\chi(y)),\\[-0.15em]
&\quad\varphi_{\mathrm{con}}(\chi(y),\chi(\mathcal{Y}_{\mathrm{rep}})),\varphi_{\mathrm{unc}}(y)\big]^{\top},\\[-0.1em]
\mathcal{H}_{\mathrm{rep}}(y)
&=\left\langle\boldsymbol{\pi}^{\mathrm{rep}},\boldsymbol{\varphi}(y)\right\rangle,
\qquad
\hat y_{\mathrm{rep}}=\arg\min_{y\in\mathcal{Y}_{\mathrm{rep}}}\mathcal{H}_{\mathrm{rep}}(y).
\end{aligned}
\label{eq:report_energy_fancy}
\end{equation}
Here $\boldsymbol{\pi}^{\mathrm{rep}}$ is inferred by the same responsibility posterior on the report lattice; $\varphi_{\mathrm{vis}}$ penalizes unsupported findings, $\varphi_{\mathrm{sem}}$ rewards clinically dense evidence statements, $\varphi_{\mathrm{con}}$ measures agreement across candidate concept states, and $\varphi_{\mathrm{unc}}$ penalizes hedging, boilerplate, and abnormal length.

\section{Experiments}
\label{sec:experiments}
\subsection{Experiment Setup}

\noindent\textbf{\textit{Datasets.}} We evaluate ECLED on both closed-ended medical VQA and open-ended report generation. The closed-ended evaluation covers SLAKE~\cite{liu2021slake}, VQA-RAD~\cite{lau2018vqarad}, IU-Xray~\cite{demner2016iu}, and MIMIC-CXR~\cite{johnson2019mimiccxr}, which stress anatomy recognition, measurement reasoning, symptom/finding identification, and report-style radiology reasoning. For open-ended generation, we use the MIMIC-CXR report-generation setting and the MIMIC-CXR-pairs benchmark in the cross-MLLM analysis. These datasets provide complementary clinical conditions: SLAKE contains multi-organ and multi-modality questions, VQA-RAD emphasizes radiology semantics, IU-Xray contains structured chest X-ray cases, and MIMIC-CXR introduces report-style uncertainty and noisy clinical labels.

\noindent\textbf{\textit{Evaluation Metrics.}} For closed-ended VQA, we report the overall accuracy together with four hallucination-type accuracies, Acc-A, Acc-M, Acc-S, and Acc-R, following the predefined anatomy, measurement, symptom/finding, and radiology-report subsets. For open-ended report generation, we report CHAIR, where lower values indicate fewer hallucinated clinical findings, and CheXbert, RadGraph, and RaTEScore, where higher values indicate better clinical label agreement, entity-relation overlap, and report-level semantic consistency.

\begin{table*}[htbp]
\centering
\setlength{\tabcolsep}{2.1pt}
\renewcommand{\arraystretch}{1.10}
\caption{Closed-ended mitigation comparison on four datasets using LLaVA-Med-1.5-7B.}
\label{tab:closed_ended_llavamed}
{\footnotesize
\resizebox{\textwidth}{!}{%
\begin{tabular}{c|ccccc|ccccc|ccccc|ccccc}
\toprule
\multirow[c]{2}{*}[-0.8ex]{\textbf{Method}}
& \multicolumn{5}{c|}{\textbf{SLAKE}}
& \multicolumn{5}{c|}{\textbf{VQA-RAD}}
& \multicolumn{5}{c|}{\textbf{IU-Xray}}
& \multicolumn{5}{c}{\textbf{MIMIC-CXR}} \\
\cmidrule(lr){2-6}
\cmidrule(lr){7-11}
\cmidrule(lr){12-16}
\cmidrule(lr){17-21}
& Acc-A & Acc-M & Acc-S & Acc-R & Acc
& Acc-A & Acc-M & Acc-S & Acc-R & Acc
& Acc-A & Acc-M & Acc-S & Acc-R & Acc
& Acc-A & Acc-M & Acc-S & Acc-R & Acc \\
\midrule
Original
& 61.0 & 38.5 & 52.8 & 45.9 & 50.2
& 64.7 & 38.7 & 51.4 & 54.7 & 51.6
& 89.2 & 66.1 & 74.7 & 88.5 & 77.2
& 82.8 & 39.0 & 68.1 & 84.7 & 68.9 \\
VCD~\cite{leng2024vcd}
& 62.9 & 35.9 & 53.5 & 49.2 & 50.8
& 64.9 & 39.6 & 52.7 & 53.4 & 52.2
& 87.6 & 66.1 & 77.6 & 92.3 & 79.1
& 82.1 & 43.5 & 67.6 & 84.7 & 69.1 \\
DoLa~\cite{chuang2023dola}
& 61.0 & 38.3 & 53.5 & 46.2 & 50.4
& 65.6 & 39.1 & 48.2 & 52.8 & 50.3
& 88.4 & 72.1 & 70.3 & 94.9 & 74.8
& 85.0 & 41.5 & 68.2 & 86.1 & 69.8 \\
OPERA~\cite{huang2024opera}
& 62.2 & 37.7 & 51.3 & 49.2 & 50.4
& 65.2 & 39.3 & 52.8 & 54.1 & 52.4
& 87.3 & \textbf{72.7} & 76.8 & 89.7 & 79.0
& 84.5 & 45.1 & 69.3 & \textbf{86.8} & 70.9 \\
AVISC~\cite{woo2024avisc}
& 63.4 & 34.3 & 50.7 & 47.7 & 49.4
& 64.7 & 38.3 & 49.1 & 52.2 & 50.2
& 82.6 & 68.5 & 64.4 & \textbf{96.2} & 69.4
& 82.8 & 44.4 & 61.6 & 85.2 & 65.8 \\
M3ID~\cite{favero2024m3id}
& 56.9 & 36.9 & 50.9 & 43.7 & 47.7
& 62.5 & 38.3 & 50.1 & 51.3 & 50.0
& 88.9 & 72.1 & 65.6 & 89.7 & 71.4
& 81.2 & 40.1 & 61.4 & 81.7 & 64.5 \\
DAMRO~\cite{gong2024damro}
& 59.8 & 37.5 & 49.1 & 44.8 & 48.3
& 64.0 & 38.5 & 48.5 & 51.6 & 49.8
& 84.7 & 69.1 & 62.3 & 89.7 & 68.1
& 82.4 & 41.0 & 61.5 & 84.0 & 65.2 \\
PAI~\cite{liu2025pai}
& 62.4 & 38.0 & 53.5 & 46.6 & 50.8
& 65.9 & 38.9 & 52.3 & 51.9 & 51.9
& 88.9 & 67.3 & 76.2 & 94.9 & 78.6
& 85.0 & 42.2 & 68.6 & 85.6 & 70.1 \\
\cmidrule(lr){1-21}
Text-side
& 66.8 & 39.8 & \textbf{67.9} & 50.3 & 57.3
& 64.9 & 40.4 & 51.5 & 54.9 & 52.2
& 89.7 & 68.5 & 77.2 & 93.4 & 79.5
& 84.0 & 41.7 & 70.7 & 85.4 & 71.0 \\
Vision-side
& 67.8 & 38.2 & 57.0 & 49.1 & 53.7
& 66.0 & 39.8 & 51.7 & 54.0 & 52.2
& 90.0 & 67.3 & 77.1 & 93.6 & 79.3
& 84.3 & 41.0 & 67.5 & 84.2 & 69.0 \\
Joint
& 66.1 & 37.2 & 62.2 & 52.8 & 55.2
& 64.5 & 38.5 & 51.1 & 56.0 & 51.7
& 89.7 & 71.5 & 76.1 & 93.6 & 78.9
& 82.3 & 41.0 & 68.5 & 86.5 & 69.5 \\
Routing
& 67.8 & 39.8 & \textbf{67.9} & 52.8 & 58.1
& 66.0 & 40.4 & 51.5 & 56.0 & 52.6
& 90.0 & 68.5 & 77.2 & 93.6 & 79.5
& 84.3 & 41.7 & 70.7 & 86.5 & 71.3 \\
\cmidrule(lr){1-21}
\textbf{ECLED}
& \textbf{75.5} & \textbf{40.6} & 66.6 & \textbf{63.2} & \textbf{61.8}
& \textbf{67.5} & \textbf{41.4} & \textbf{57.7} & \textbf{65.9} & \textbf{57.2}
& \textbf{92.9} & 61.8 & \textbf{79.3} & 92.3 & \textbf{80.9}
& \textbf{85.8} & \textbf{48.0} & \textbf{71.2} & 86.5 & \textbf{72.6} \\
\bottomrule
\end{tabular}%
}}
\vspace{0.1mm}
\begin{flushleft}
\scriptsize
\textit{Note:} Text-side, Vision-side, Joint, and Routing are prior variants~\cite{hao2026synergistic}; Text-side and Vision-side indicate ROI evidence injection from the textual and visual sides, respectively, Joint uses both interventions simultaneously, and Routing selects the intervention branch according to predefined question/task types.
\end{flushleft}
\end{table*}

\begin{table*}[t]
\centering
\setlength{\tabcolsep}{4pt}
\renewcommand{\arraystretch}{1.15}
\caption{Open-ended mitigation comparison on MIMIC-CXR using LLaVA-Med-1.5-7B.}
\label{tab:open_ended_llavamed}
{\scriptsize
\resizebox{\textwidth}{!}{%
\begin{tabular}{c|cccccccc|ccc|c}
\toprule
\textbf{Metric}
& \textbf{Original} & \textbf{VCD} & \textbf{DoLa} & \textbf{OPERA} & \textbf{AVISC} & \textbf{M3ID} & \textbf{DAMRO} & \textbf{PAI}
& \textbf{Text-side} & \textbf{Vision-side} & \textbf{Joint}
& \textbf{ECLED} \\
\midrule
CHAIR\textcolor{red}{$\downarrow$}
& 19.7 & 21.1 & 23.9 & 21.0 & 19.2 & 18.2 & 18.3 & 24.1
& 17.5 & 12.8 & 17.5
& \textbf{11.5} \\
CheXbert\textcolor{red}{$\uparrow$}
& 18.4 & 17.9 & 20.5 & 18.6 & 16.1 & 18.8 & 18.1 & \textbf{23.1}
& 18.9 & 19.1 & 19.1
& 18.1 \\
RadGraph\textcolor{red}{$\uparrow$}
& 5.0 & 5.2 & 7.5 & 5.0 & 4.1 & 4.0 & 5.0 & \textbf{9.1}
& 6.2 & 6.4 & 6.3
& 8.2 \\
RaTEScore\textcolor{red}{$\uparrow$}
& 39.5 & 39.8 & 39.1 & 41.4 & 40.3 & 38.9 & 39.9 & 37.9
& \textbf{44.2} & 44.1 & 43.9
& 44.1 \\
\bottomrule
\end{tabular}%
}}
\end{table*}

\noindent\textbf{\textit{Implementation Details.}} The main comparisons use LLaVA-Med-1.5-7B~\cite{li2023llavamed} under the same data splits, prompts, ROI/detection inputs, and evaluation scripts as the prior baselines~\cite{hao2026synergistic}. ECLED and all ROI-based baselines (Text-side, Vision-side, Joint, and Routing) receive the exact same sample-level ROI inputs, whereas non-ROI baselines retain their original inputs. We compare with VCD~\cite{leng2024vcd}, DoLa~\cite{chuang2023dola}, OPERA~\cite{huang2024opera}, AVISC~\cite{woo2024avisc}, M3ID~\cite{favero2024m3id}, DAMRO~\cite{gong2024damro}, PAI~\cite{liu2025pai}, and the prior Text-side, Vision-side, Joint, and Routing variants~\cite{hao2026synergistic}. For cross-MLLM analysis, we apply the same ECLED formulation to Qwen3-VL-8B~\cite{bai2025qwen3vl} and InternVL3.5-8B~\cite{wang2025internvl35} with architecture-specific visual-token adaptation while keeping the evaluation protocol fixed. 

\begin{figure*}[t]
\centering
\includegraphics[width=\textwidth]{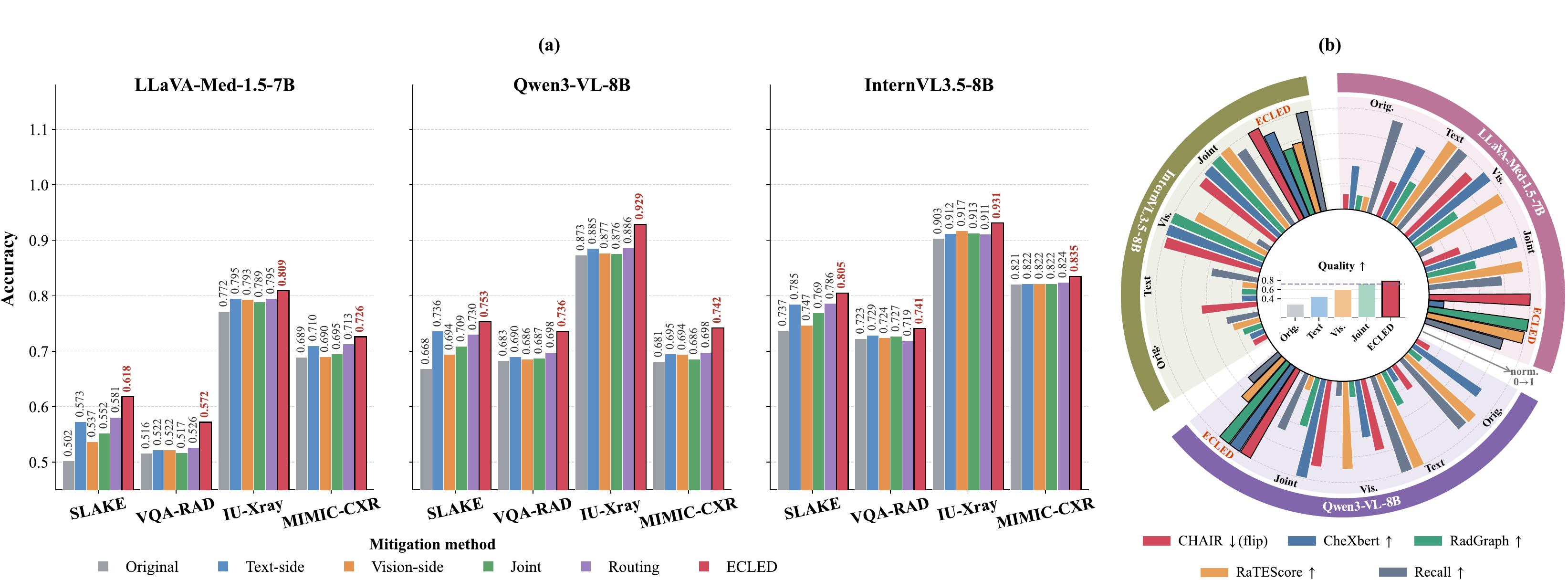}
\caption{Cross-MLLM analysis of ECLED across closed-ended and open-ended evaluations. Figure~\ref{fig:cross_backbone}(a) shows closed-ended raw accuracy across four datasets and three representative MLLMs, where higher bars are better. Figure~\ref{fig:cross_backbone}(b) shows open-ended MIMIC-CXR-pairs comparison, where CHAIR is flipped; larger radial values indicate better balanced generation quality.}
\Description{A combined figure comparing ECLED across MLLMs. The left side shows grouped bars for closed-ended accuracy over four datasets, and the right side shows normalized open-ended metrics on a radial chart.}
\label{fig:cross_backbone}
\end{figure*}

\subsection{Main Results}
\noindent\textbf{\textit{Closed-ended results.}} Table~\ref{tab:closed_ended_llavamed} reports the LLaVA-Med-1.5-7B closed-ended VQA results. ECLED achieves the best overall accuracy on all four datasets, raising the average from $62.0\%$ for Original and $65.5\%$ for Routing to $68.1\%$. Compared with Routing, ECLED improves SLAKE from $58.1\%$ to $61.8\%$, VQA-RAD from $52.6\%$ to $57.2\%$, IU-Xray from $79.5\%$ to $80.9\%$, and MIMIC-CXR from $71.3\%$ to $72.6\%$.

\noindent\textbf{\textit{What the prior variants reveal.}} The prior variants~\cite{hao2026synergistic} expose a useful asymmetry. Text-side evidence mainly helps semantic/finding hallucinations, e.g., SLAKE Acc-S $52.8\% \to 67.9\%$ and MIMIC-CXR Acc-S $68.1\% \to 70.7\%$, while Vision-side evidence better supports anatomy/localization, e.g., SLAKE Acc-A $61.0\% \to 67.8\%$. Direct Joint fusion is not additive, dropping to $55.2\%$ on SLAKE and $69.5\%$ on MIMIC-CXR. Routing reduces this conflict with a predefined task-type rule; ECLED keeps the benefit but replaces the discrete rule with continuous latent responsibility.

\noindent\textbf{\textit{Open-ended results.}} Table~\ref{tab:open_ended_llavamed} reports open-ended MIMIC-CXR generation on LLaVA-Med-1.5-7B. ECLED obtains the lowest CHAIR score ($11.5$), compared with $19.7$ for Original, $12.8$ for Vision-side, and $17.5$ for Joint. It also improves RadGraph from $6.3$ under Joint to $8.2$ and keeps RaTEScore at $44.1$. Unlike PAI, whose CHAIR rises to $24.1$, ECLED keeps the balance between hallucination suppression and clinical quality centered on evidence-supported generation.

\noindent\textbf{\textit{Main-result summary.}} Across both task formats, ECLED improves closed-ended candidate selection and open-ended hallucination suppression under the same evidence-constrained latent energy principle.

\begin{table*}[htbp]
\centering
\scriptsize
\setlength{\tabcolsep}{3.6pt}
\renewcommand{\arraystretch}{1.10}
\caption{Hallucination-type gains of ECLED under two references. Values are average improvements (\%).}
\label{tab:hallucination_type_gains}
\resizebox{\textwidth}{!}{%
\begin{tabular}{l|ccccc|ccccc}
\toprule
\multirow{2}{*}{\textbf{MLLM}} & \multicolumn{5}{c|}{\textbf{$\Delta$ vs Original}} & \multicolumn{5}{c}{\textbf{$\Delta$ vs Routing}} \\
\cmidrule(lr){2-6}\cmidrule(lr){7-11}
& \textbf{Acc-A} & \textbf{Acc-M} & \textbf{Acc-S} & \textbf{Acc-R} & \textbf{Acc}
& \textbf{Acc-A} & \textbf{Acc-M} & \textbf{Acc-S} & \textbf{Acc-R} & \textbf{Acc} \\
\midrule
LLaVA-Med-1.5-7B & +6.00 & +2.38 & +6.95 & +8.53 & +6.15 & +3.40 & -0.40 & +1.82 & +4.75 & +2.68 \\
Qwen3-VL-8B      & +7.00 & +11.38 & +4.65 & +14.94 & +6.39 & +3.97 & +8.10 & +1.03 & +12.79 & +3.71 \\
InternVL3.5-8B   & +4.17 & +5.22 & +2.96 & +1.64 & +3.19 & +3.20 & +3.89 & +0.43 & +1.01 & +1.79 \\
\bottomrule
\end{tabular}%
}
\end{table*}

\subsection{Analysis and Discussion}
\noindent\textbf{\textit{Cross-MLLM analysis.}} Figure~\ref{fig:cross_backbone} consolidates the cross-MLLM results that were previously reported in separate closed-ended and open-ended tables. In Figure~\ref{fig:cross_backbone}(a), ECLED improves the closed-ended four-dataset average over Routing from $65.4\%$ to $68.1\%$ on LLaVA-Med-1.5-7B, from $75.3\%$ to $79.0\%$ on Qwen3-VL-8B, and from $81.0\%$ to $82.8\%$ on InternVL3.5-8B. The gains are $+2.7\%$, $+3.7\%$, and $+1.8\%$, showing that the method is not tied to one MLLM family or one tokenization scheme. Figure~\ref{fig:cross_backbone}(b) gives the corresponding open-ended view on MIMIC-CXR-pairs. ECLED reaches CHAIR scores of $11.49$, $11.02$, and $8.45$ on LLaVA-Med, Qwen3-VL, and InternVL, respectively, while keeping strong clinical-quality metrics such as RadGraph $8.23$ on LLaVA-Med, RadGraph $9.38$ on Qwen3-VL, and Recall $39.97$ on InternVL. On LLaVA-Med ($13.27 \to 12.24$) and Qwen3-VL ($38.78 \to 36.56$), lower CHAIR is accompanied by a modest Recall trade-off because conservative evidence-constrained selection omits weakly supported findings, whereas InternVL3.5 improves both CHAIR and Recall simultaneously ($38.35 \to 39.97$). \takeaway{ECLED is not an LLaVA-Med-specific trick: the same latent evidence-scoring principle improves LLaVA-Med, Qwen3-VL, and InternVL, while preserving a favorable open-ended hallucination-quality balance.}

\noindent\textbf{\textit{Hallucination-type analysis.}} Table~\ref{tab:hallucination_type_gains} breaks down the closed-ended gains by hallucination type under two references: improvement over Original and improvement over the Routing baseline. Against Original, ECLED improves the average by $+6.15\%$ on LLaVA-Med, $+6.39\%$ on Qwen3-VL, and $+3.19\%$ on InternVL. The largest type-specific gains are measurement on Qwen3-VL ($+11.38$), radiology/report reasoning on Qwen3-VL ($+14.94$), and symptom/finding on LLaVA-Med ($+6.95$). Against Routing, ECLED still adds $+2.68\%$, $+3.71\%$, and $+1.79\%$ on the three MLLMs. \takeaway{ECLED improves both the original models and the Routing baseline, with the largest margins on types where evidence reliability changes sharply across samples.}

\begin{figure*}[t]
\centering
\includegraphics[width=\textwidth]{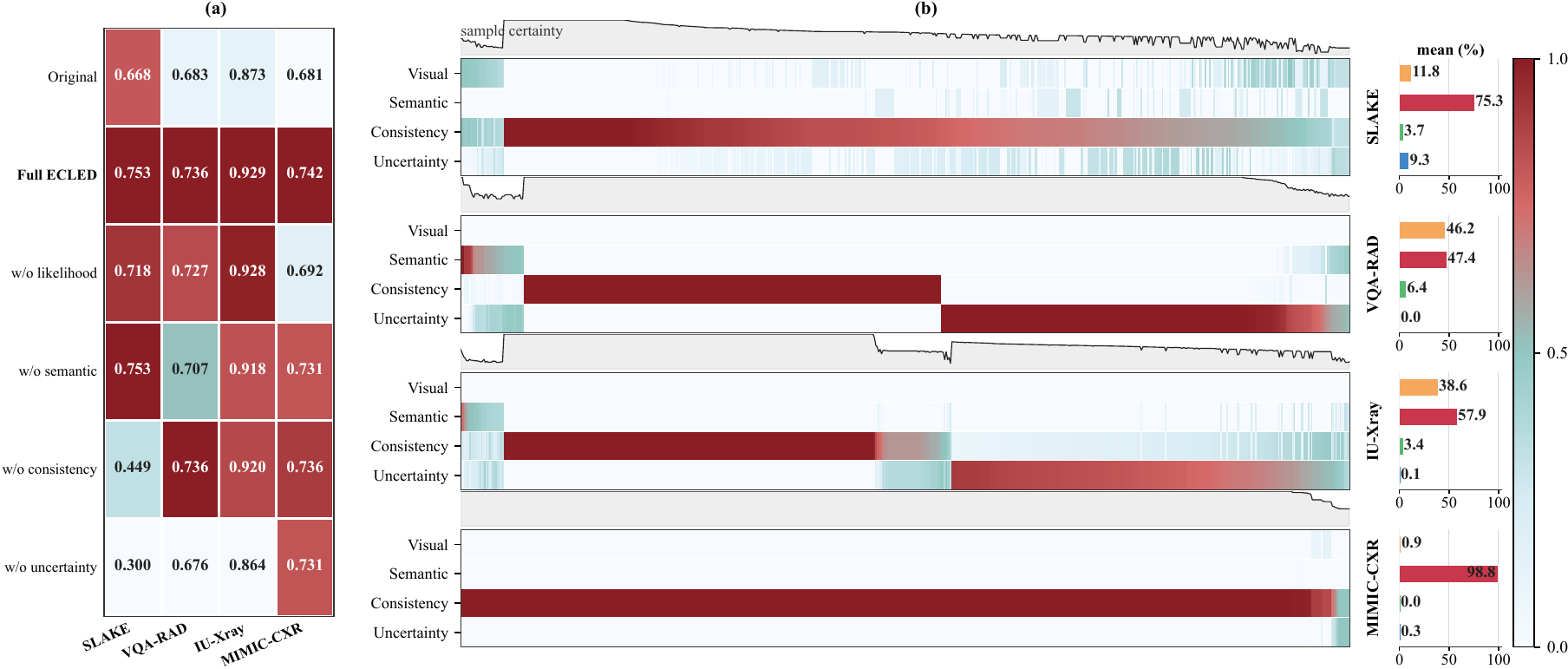}
\caption{Component ablation and sample-level latent responsibility of ECLED. (a) Closed-ended component ablation on Qwen3-VL-8B using frozen trace replay; cell values are dataset accuracies, showing that full ECLED achieves the best average performance and that removing posterior consistency or uncertainty margin causes the strongest degradation. (b) Sample-level responsibility landscape from the frozen Qwen3-VL-8B and InternVL3.5-8B closed-ended traces. Each column is one sample and warmer colors indicate higher responsibility for the corresponding mediator.
}
\Description{A diagnostic figure with a component-ablation heatmap on the left and sample-level latent responsibility traces with dataset summaries on the right.}
\label{fig:responsibility_fingerprint}
\end{figure*}

\noindent\textbf{\textit{Component evidence and latent responsibility.}} Figure~\ref{fig:responsibility_fingerprint} consolidates component ablation and sample-level responsibility. Figure~\ref{fig:responsibility_fingerprint}(a) shows that full ECLED improves the Qwen3-VL-8B closed-ended average from $72.6\%$ to $79.0\%$ ($+6.4\%$). Removing candidate likelihood reduces the average to $76.6\%$, removing semantic evidence reduces it to $77.7\%$, removing posterior consistency reduces it to $71.0\%$, and removing uncertainty margin reduces it further to $64.2\%$. The most severe failures are visible on SLAKE, where the score drops from $75.3\%$ to $44.9\%$ without posterior consistency and to $30.0\%$ without uncertainty margin. \takeaway{ECLED's gain is compositional: no single energy term is sufficient, and posterior consistency plus uncertainty calibration are critical for ambiguity-sensitive subsets.}

Figure~\ref{fig:responsibility_fingerprint}(b) explains how the same formulation adapts without a discrete router. The dataset-level means show that SLAKE assigns most responsibility to consistency ($75.3\%$), but still uses uncertainty ($11.8\%$) and visual evidence ($9.3\%$). VQA-RAD is nearly split between consistency ($47.4\%$) and uncertainty ($46.2\%$), while IU-Xray also mixes consistency ($57.9\%$) and uncertainty ($38.6\%$). MIMIC-CXR is dominated by consistency ($98.8\%$), with almost no semantic responsibility ($0.0\%$). \takeaway{The responsibility distribution is direct evidence against a fixed routing rule: the posterior becomes consistency-dominant on MIMIC-CXR, but reallocates mass to uncertainty or visual evidence when the sample is ambiguous.}

Therefore, Figure~\ref{fig:responsibility_fingerprint}(a) and Figure~\ref{fig:responsibility_fingerprint}(b) jointly support the central design choice: ECLED replaces discrete routing with evidence-constrained latent energy decoding that adapts across all datasets and MLLM behaviors.

\begin{figure*}[t]
\centering
\includegraphics[width=\textwidth]{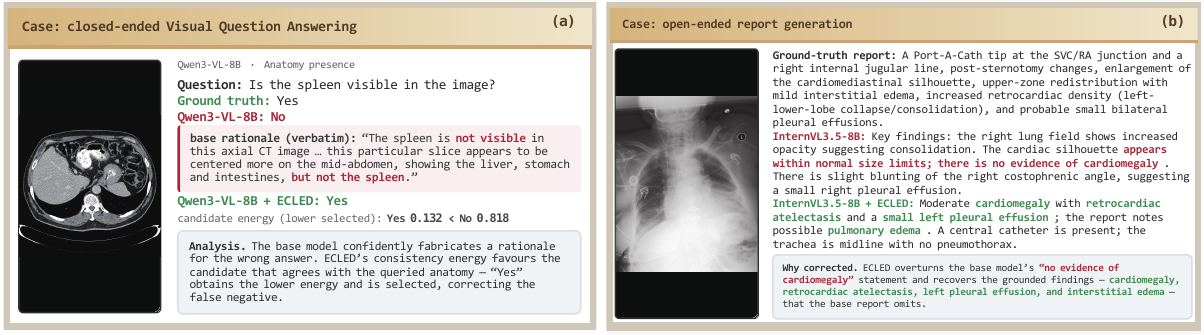}
\caption{Qualitative case studies of ECLED on closed-ended VQA and open-ended report generation. The examples show that ECLED corrects baseline responses by matching predictions to evidence-supported latent responsibilities and suppresses unsupported clinical statements while preserving image-grounded findings.}
\Description{Qualitative closed-ended and open-ended medical examples comparing baseline outputs with ECLED outputs and evidence-supported corrections.}
\label{fig:case_study}
\end{figure*}

\noindent\textbf{\textit{Qualitative case study.}}
Figure~\ref{fig:case_study} presents representative closed-ended VQA and open-ended report generation cases. The closed-ended cases illustrate the same behavior quantified in Table~\ref{tab:closed_ended_llavamed}: ECLED raises LLaVA-Med overall accuracy from Routing's $58.1$ to $61.8$ on SLAKE and from $52.6$ to $57.2$ on VQA-RAD. In the examples, the correction is not triggered by a manually specified question-type route; the final answer follows posterior inference over evidence energies. \takeaway{The qualitative corrections correspond to the responsibility analysis in Figure~\ref{fig:responsibility_fingerprint}: consistency resolves entity-evidence mismatch, while uncertainty suppresses over-confident abnormality claims when the visual or semantic evidence is unstable.}

The open-ended report example further shows that ECLED removes unsupported or contradictory clinical descriptions while keeping image-grounded findings. This matches Table~\ref{tab:open_ended_llavamed}, where CHAIR decreases from $19.7$ for Original and $17.5$ for Joint to $11.5$ for ECLED, while RadGraph increases from $6.3$ for Joint to $8.2$. \takeaway{The qualitative improvement is not just a cleaner-looking sentence: it reflects a measurable reduction in hallucinated findings together with better entity-relation agreement.}
\begin{table}[t]
\centering
\setlength{\tabcolsep}{3.0pt}
\renewcommand{\arraystretch}{1.10}
\caption{Efficiency analysis of different hallucination mitigation methods on LLaVA-Med-1.5-7B. Relative cost is normalized by token latency against Original.}
\label{tab:efficiency_analysis}
{
\resizebox{\columnwidth}{!}{%
\begin{tabular}{c|ccccc}
\toprule
\textbf{Method}
& CHAIR\textcolor{red}{$\downarrow$}
& Token Latency\textcolor{red}{$\downarrow$}
& Peak Memory\textcolor{red}{$\downarrow$}
& Rel. Cost\textcolor{red}{$\downarrow$}
& Est. Time\textcolor{red}{$\downarrow$} \\
& (\%) & (ms) & (MB) & ($\times$) & VQA / Report (s) \\
\midrule
Original & 19.7 & 87.425  & 15251.609 & 1.00$\times$ & 0.17 / 4.37 \\
VCD~\cite{leng2024vcd}      & 21.1 & 176.922 & 15436.120 & 2.02$\times$ & 0.35 / 8.85 \\
DoLa~\cite{chuang2023dola}     & 23.9 & 186.686 & 15776.787 & 2.14$\times$ & 0.37 / 9.33 \\
OPERA~\cite{huang2024opera}    & 21.0 & 652.027 & 20963.106 & 7.46$\times$ & 1.30 / 32.60 \\
AVISC~\cite{woo2024avisc}    & 19.2 & 106.004 & 16312.093 & 1.21$\times$ & 0.21 / 5.30 \\
M3ID~\cite{favero2024m3id}     & 18.2 & 355.808 & 15285.489 & 4.07$\times$ & 0.71 / 17.79 \\
DAMRO~\cite{gong2024damro}    & 18.3 & 119.221 & 15463.099 & 1.36$\times$ & 0.24 / 5.96 \\
PAI~\cite{liu2025pai}      & 24.1 & 252.939 & 15256.534 & 2.89$\times$ & 0.51 / 12.65 \\
\midrule
\textbf{ECLED} & \textbf{11.5} & 257.958 & 15600.817 & 2.95$\times$ & 0.52 / 12.90 \\
\bottomrule
\end{tabular}%
}}
\end{table}

\noindent\textbf{\textit{Efficiency analysis.}}
Table~\ref{tab:efficiency_analysis} reports the runtime cost of ECLED against representative inference-time hallucination mitigation baselines on LLaVA-Med-1.5-7B. ECLED has a token latency of $257.958$ ms, corresponding to $2.95\times$ the original model; this is close to PAI ($2.89\times$) and substantially lower than OPERA ($7.46\times$). Under the representative 2-token VQA and 50-token report estimates, ECLED costs $0.52$ s per VQA answer and $12.90$ s per report, compared with $1.30$ s and $32.60$ s for OPERA. Peak memory remains comparable to common decoding baselines ($15600.817$ MB for ECLED versus $15251.609$ MB for Original and $15256.534$ MB for PAI). \takeaway{ECLED pays a moderate decoding overhead for the lowest CHAIR score ($11.5$), but avoids the very high latency and memory profile of heavier mitigation methods.}

\section{Conclusion}

This paper studies hallucination mitigation for biomedical MLLMs from the perspective of evidence-governed inference. We identify medical hallucination as an evidence-allocation failure across visual grounding, anatomical semantics, consistency, and uncertainty, and propose \textbf{ECLED}, a training-free posterior-energy decoding framework. Instead of relying on fixed text-side, vision-side, joint, or routing choices, ECLED constructs a sample-specific evidence state, represents each candidate answer or report through a latent energy state, and infers mediator responsibilities that determine how different evidence sources should contribute to the final prediction.

Extensive experiments on closed-ended medical VQA and open-ended MIMIC-CXR report generation show that ECLED improves both candidate selection and hallucination suppression across representative MLLMs. On closed-ended VQA, it improves average accuracy over the original MLLMs from $62.0\%$ to $68.1\%$, $72.6\%$ to $79.0\%$, and $79.6\%$ to $82.8\%$. On report generation, it reduces CHAIR from $19.7$ to $11.5$, $12.8$ to $11.0$, and $9.8$ to $8.5$, while maintaining clinical evidence alignment. Component ablations, responsibility analysis, qualitative cases, and efficiency results further suggest that ECLED improves trustworthiness by assigning evidence responsibility continuously rather than committing to predefined intervention rules. These findings position ECLED as a practical step toward reliable biomedical MLLMs whose outputs remain constrained by image-grounded and semantically valid evidence.

\section{Limitations and Ethical Considerations}

\noindent\textbf{\textit{Limitations.}} ECLED is a training-free decoding framework, so its effectiveness depends on the evidence available at inference time. The ROI evidence may be incomplete, noisy, or anatomically coarse, especially for subtle abnormalities, non-local findings, and images with acquisition artifacts. The open-ended setting also depends on the quality and diversity of the candidate report pool; if all candidate reports miss a rare but important finding, posterior-energy selection cannot recover it. Although ECLED avoids model finetuning and keeps memory overhead close to common inference-time baselines, it introduces additional decoding cost because multiple evidence conditions must be evaluated. Finally, our experiments cover representative biomedical MLLMs and radiology-centered datasets, but broader validation is still needed for other modalities, institutions, languages, disease distributions, and real clinical workflows.

\noindent\textbf{\textit{Ethical considerations.}} ECLED is designed to reduce unsupported medical claims, not to replace expert clinical judgment. Its outputs should be treated as decision-support evidence and must be reviewed by qualified clinicians before use in diagnosis, triage, or treatment planning. Because the method uses medical images, reports, and derived regional evidence, deployment should follow strict data governance requirements, including de-identification, access control, audit logging, and compliance with institutional privacy policies. Bias may persist when training or evaluation data under-represent certain patient groups, imaging devices, clinical sites, or disease presentations. We therefore recommend reporting subgroup performance, monitoring failure cases after deployment, and keeping human oversight in the loop. The goal of ECLED is to make biomedical MLLMs more evidence-aware and auditable, while recognizing that no decoding-time mitigation can eliminate all clinical or scientific risk.

\section{Generative AI Usage}
Generative AI tools were used only for language polishing and editorial assistance during manuscript preparation. They were not used to generate scientific hypotheses, design the method, conduct experiments, analyze data, create results, or make clinical interpretations. All technical content, experimental results, and claims were written, checked, and approved by the authors.

\begin{acks}
This work was supported by the National Key R\&D Program of China under Grant No.~2025YFE0216500, and by the IN-CYPHER programme, which is supported by the National Research Foundation, Prime Minister's Office, Singapore, under its Campus for Research Excellence and Technological Enterprise (CREATE) programme.
\end{acks}

\bibliographystyle{ACM-Reference-Format}
\bibliography{references}

\appendix
\section*{Appendix}
\addcontentsline{toc}{section}{Appendix}

\noindent\textbf{Statement:} This appendix provides supplementary material for reproducibility and qualitative auditing. All main claims, required analyses, limitations, ethical considerations, and acknowledgments are contained in the main paper. The appendix reports detailed numerical tables behind the compact main-text summaries and six additional qualitative case studies under the same evaluation protocol.

\section{Additional Quantitative Results}
\label{app:additional_quantitative_results}

This appendix provides the full numerical tables behind the compact analyses in the main text. Tables~\ref{tab:app_closed_cross_mllm_slake_vqarad} and~\ref{tab:app_closed_cross_mllm_iuxray_mimic} report the detailed closed-ended metrics (\%) across datasets and MLLMs. Table~\ref{tab:app_open_cross_mllm_main} reports the corresponding open-ended report-generation metrics.

\section{Additional Qualitative Case Studies}
\label{app:additional_case_studies}

\begin{figure*}[t]
\centering
\includegraphics[width=\textwidth]{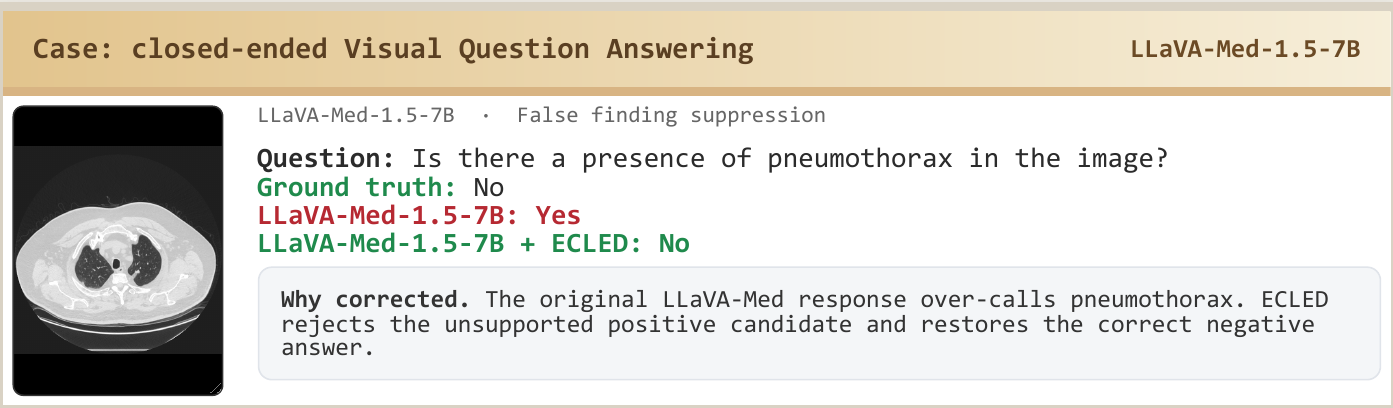}
\caption{Additional LLaVA-Med closed-ended VQA case.}
\Description{A qualitative LLaVA-Med closed-ended VQA example comparing the original output and ECLED output.}
\label{fig:app_case_llavamed_vqa}
\end{figure*}

\begin{figure*}[t]
\centering
\includegraphics[width=\textwidth]{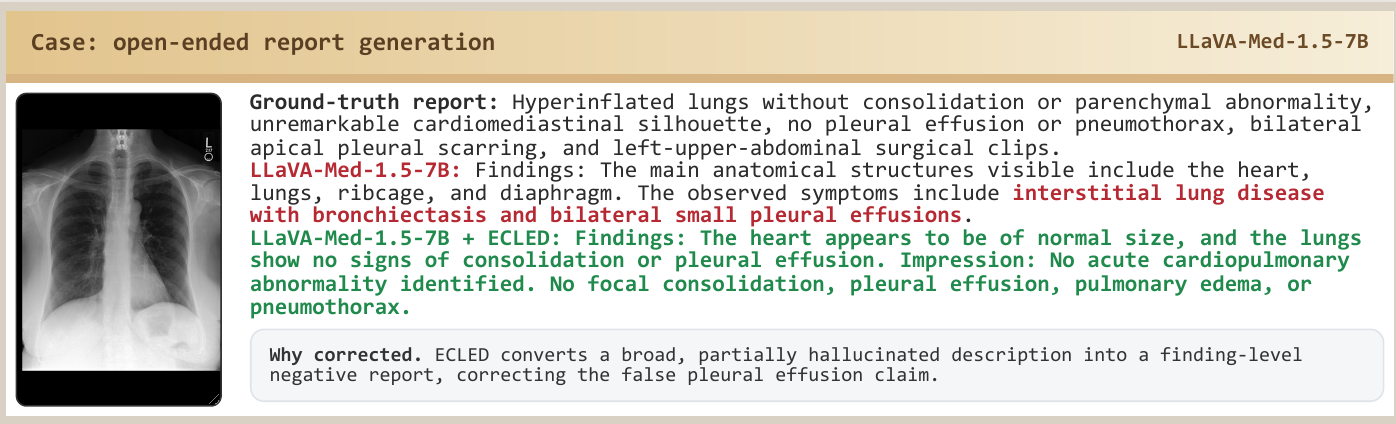}
\caption{Additional LLaVA-Med report-generation case.}
\Description{A qualitative LLaVA-Med report-generation example comparing the original output and ECLED output.}
\label{fig:app_case_llavamed_rg}
\end{figure*}

\begin{figure*}[t]
\centering
\includegraphics[width=\textwidth]{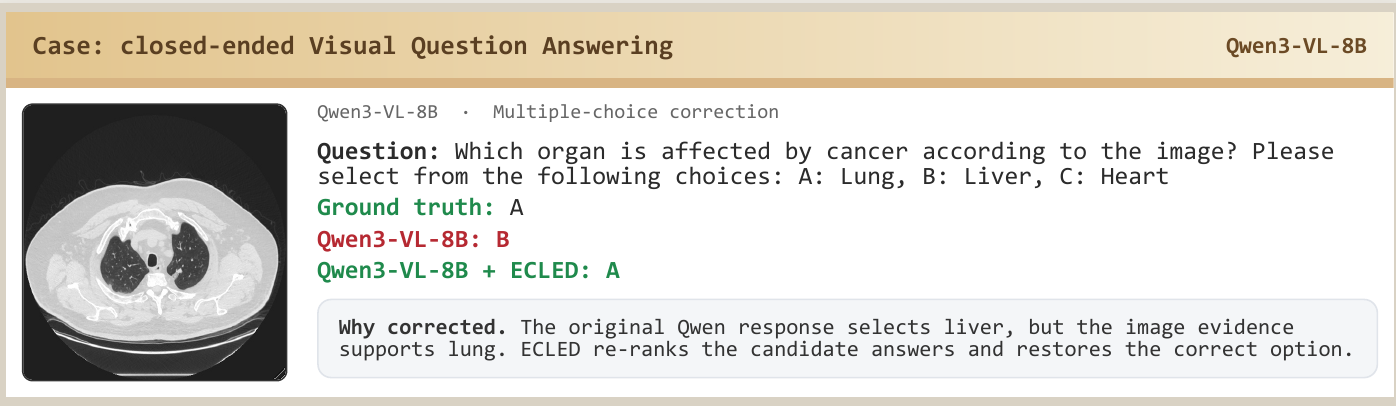}
\caption{Additional Qwen3-VL closed-ended VQA case.}
\Description{A qualitative Qwen3-VL closed-ended VQA example comparing the original output and ECLED output.}
\label{fig:app_case_qwen_vqa}
\end{figure*}

\begin{figure*}[t]
\centering
\includegraphics[width=\textwidth]{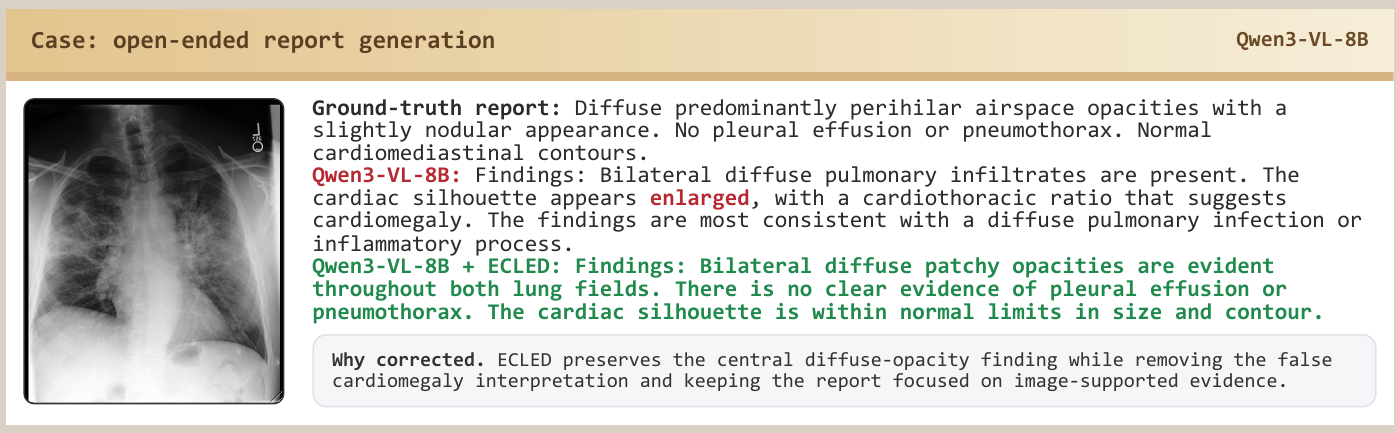}
\caption{Additional Qwen3-VL report-generation case.}
\Description{A qualitative Qwen3-VL report-generation example comparing the original output and ECLED output.}
\label{fig:app_case_qwen_rg}
\end{figure*}

\begin{figure*}[t]
\centering
\includegraphics[width=\textwidth]{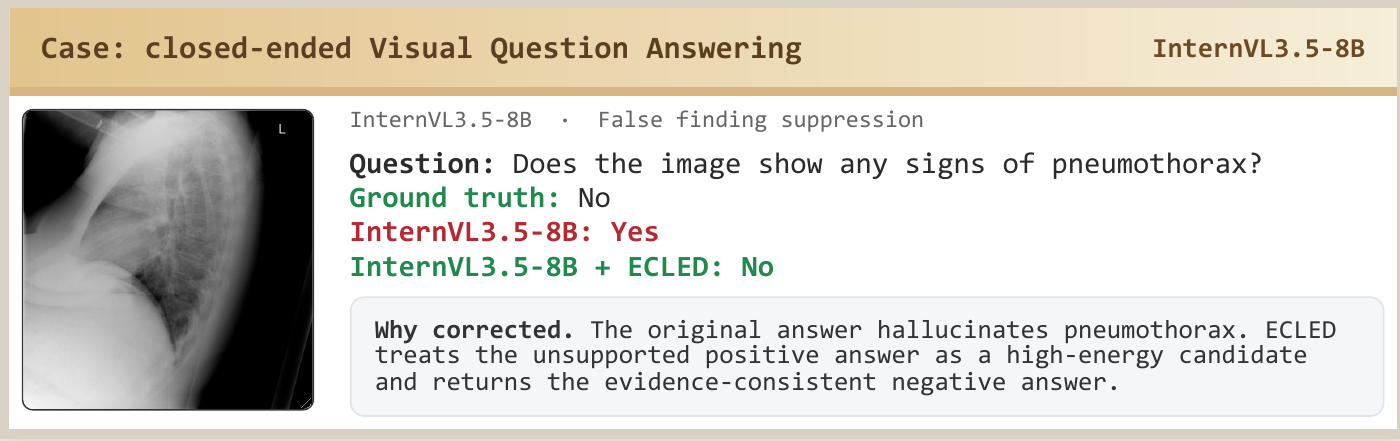}
\caption{Additional InternVL3.5 closed-ended VQA case.}
\Description{A qualitative InternVL3.5 closed-ended VQA example comparing the original output and ECLED output.}
\label{fig:app_case_internvl_vqa}
\end{figure*}

\begin{figure*}[t]
\centering
\includegraphics[width=\textwidth]{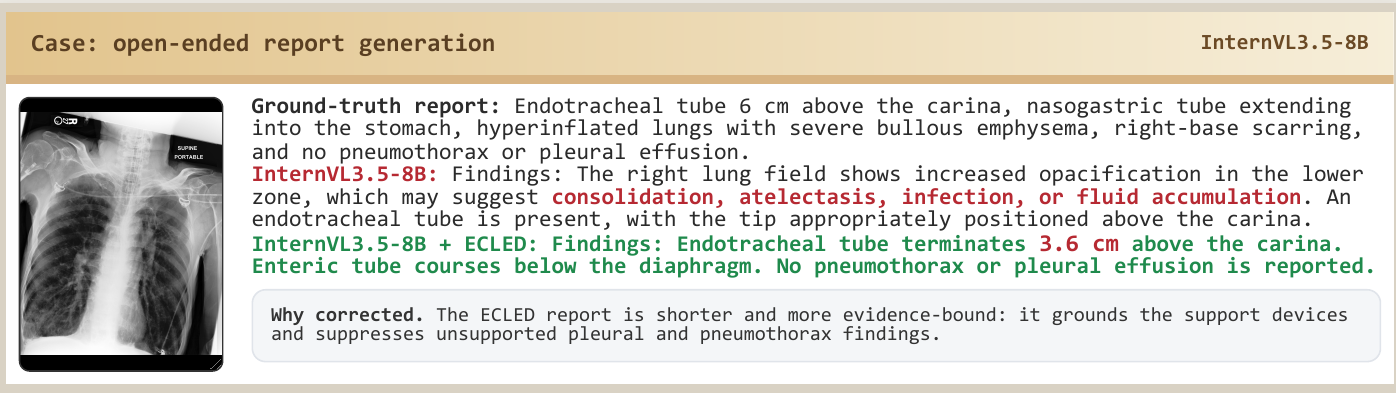}
\caption{Additional InternVL3.5 report-generation case.}
\Description{A qualitative InternVL3.5 report-generation example comparing the original output and ECLED output.}
\label{fig:app_case_internvl_rg}
\end{figure*}

We provide six supplementary qualitative cases after the detailed quantitative results (Figures~\ref{fig:app_case_llavamed_vqa}--\ref{fig:app_case_internvl_rg}). These cases cover LLaVA-Med, Qwen3-VL, and InternVL3.5, with one closed-ended VQA example and one open-ended report-generation example for each MLLM. Red text marks unsupported or incorrect outputs, while green text marks ECLED outputs that are better aligned with image-grounded or report-grounded evidence.

\begin{table*}[t]
\centering
\scriptsize
\setlength{\tabcolsep}{4.2pt}
\renewcommand{\arraystretch}{1.10}
\caption{Detailed closed-ended cross-MLLM analysis (\%) on SLAKE and VQA-RAD.}
\label{tab:app_closed_cross_mllm_slake_vqarad}
\resizebox{0.92\textwidth}{!}{%
\begin{tabular}{ll|ccccc|ccccc}
\toprule
\multirow{2}{*}{\textbf{MLLM}} & \multirow{2}{*}{\textbf{Mitigation}}
& \multicolumn{5}{c|}{\textbf{SLAKE}}
& \multicolumn{5}{c}{\textbf{VQA-RAD}} \\
\cmidrule(lr){3-7}\cmidrule(lr){8-12}
& & \textbf{Acc-A} & \textbf{Acc-M} & \textbf{Acc-S} & \textbf{Acc-R} & \textbf{Acc}
& \textbf{Acc-A} & \textbf{Acc-M} & \textbf{Acc-S} & \textbf{Acc-R} & \textbf{Acc} \\
\midrule
\multirow{6}{*}{LLaVA-Med-1.5-7B}
& Original    & 61.0 & 38.5 & 52.8 & 45.9 & 50.2 & 64.7 & 38.7 & 51.4 & 54.7 & 51.6 \\
& Text-side   & 66.8 & 39.8 & 67.9 & 50.3 & 57.3 & 64.9 & 40.4 & 51.5 & 54.9 & 52.2 \\
& Vision-side & 67.8 & 38.2 & 57.0 & 49.1 & 53.7 & 66.0 & 39.8 & 51.7 & 54.0 & 52.2 \\
& Joint       & 66.1 & 37.2 & 62.2 & 52.8 & 55.2 & 64.5 & 38.5 & 51.1 & 56.0 & 51.7 \\
& Routing     & 67.8 & 39.8 & 67.9 & 52.8 & 58.1 & 66.0 & 40.4 & 51.5 & 56.0 & 52.6 \\
& ECLED       & \textbf{75.5} & \textbf{40.6} & 66.6 & \textbf{63.2} & \textbf{61.8} & \textbf{67.5} & \textbf{41.4} & \textbf{57.7} & \textbf{65.9} & \textbf{57.2} \\
\midrule
\multirow{6}{*}{Qwen3-VL-8B}
& Original    & 75.7 & 60.7 & 59.8 & 73.4 & 66.8 & 70.6 & 62.5 & 69.4 & 70.9 & 68.3 \\
& Text-side   & 81.6 & 63.8 & 72.5 & 77.1 & 73.6 & 72.3 & 66.1 & 69.0 & 69.1 & 69.0 \\
& Vision-side & 83.0 & 61.9 & 61.8 & 72.3 & 69.4 & 72.8 & 64.0 & 67.8 & 72.2 & 68.6 \\
& Joint       & 76.2 & 62.2 & 72.7 & 71.9 & 70.9 & 69.7 & 63.6 & 69.3 & 73.4 & 68.7 \\
& Routing     & 83.0 & 63.8 & 72.5 & 71.9 & 73.0 & 72.8 & 66.1 & 69.0 & 73.4 & 69.8 \\
& ECLED       & 81.9 & \textbf{65.8} & 71.2 & \textbf{85.8} & \textbf{75.3} & \textbf{75.7} & \textbf{69.8} & \textbf{71.0} & \textbf{83.2} & \textbf{73.6} \\
\midrule
\multirow{6}{*}{InternVL3.5-8B}
& Original    & 79.1 & 61.4 & 70.5 & 87.8 & 73.7 & 74.2 & 67.9 & 70.3 & 81.6 & 72.3 \\
& Text-side   & 81.6 & 66.4 & 79.9 & 88.6 & 78.5 & 78.8 & 66.9 & 70.2 & 81.0 & 72.9 \\
& Vision-side & 82.3 & 62.2 & 70.1 & 88.6 & 74.7 & 74.0 & 67.7 & 70.7 & 81.6 & 72.4 \\
& Joint       & 80.4 & 64.0 & 78.0 & 88.2 & 76.9 & 76.9 & 67.7 & 70.3 & 80.7 & 72.7 \\
& Routing     & 82.3 & 66.4 & 79.9 & 88.2 & 78.6 & 74.0 & 66.9 & 70.2 & 80.7 & 71.9 \\
& ECLED       & \textbf{83.6} & \textbf{72.8} & 78.8 & \textbf{89.8} & \textbf{80.5} & \textbf{79.0} & \textbf{68.9} & \textbf{71.3} & \textbf{82.3} & \textbf{74.1} \\
\bottomrule
\end{tabular}%
}
\end{table*}

\begin{table*}[t]
\centering
\scriptsize
\setlength{\tabcolsep}{4.2pt}
\renewcommand{\arraystretch}{1.10}
\caption{Detailed closed-ended cross-MLLM analysis (\%) on IU-Xray and MIMIC-CXR.}
\label{tab:app_closed_cross_mllm_iuxray_mimic}
\resizebox{0.92\textwidth}{!}{%
\begin{tabular}{ll|ccccc|ccccc}
\toprule
\multirow{2}{*}{\textbf{MLLM}} & \multirow{2}{*}{\textbf{Mitigation}}
& \multicolumn{5}{c|}{\textbf{IU-Xray}}
& \multicolumn{5}{c}{\textbf{MIMIC-CXR}} \\
\cmidrule(lr){3-7}\cmidrule(lr){8-12}
& & \textbf{Acc-A} & \textbf{Acc-M} & \textbf{Acc-S} & \textbf{Acc-R} & \textbf{Acc}
& \textbf{Acc-A} & \textbf{Acc-M} & \textbf{Acc-S} & \textbf{Acc-R} & \textbf{Acc} \\
\midrule
\multirow{6}{*}{LLaVA-Med-1.5-7B}
& Original    & 89.2 & 66.1 & 74.7 & 88.5 & 77.2 & 82.8 & 39.0 & 68.1 & 84.7 & 68.9 \\
& Text-side   & 89.7 & 68.5 & 77.2 & 93.4 & 79.5 & 84.0 & 41.7 & 70.7 & 85.4 & 71.0 \\
& Vision-side & 90.0 & 67.3 & 77.1 & 93.6 & 79.3 & 84.3 & 41.0 & 67.5 & 84.2 & 69.0 \\
& Joint       & 89.7 & 71.5 & 76.1 & 93.6 & 78.9 & 82.3 & 41.0 & 68.5 & 86.5 & 69.5 \\
& Routing     & 90.0 & 68.5 & 77.2 & 93.6 & 79.5 & 84.3 & 41.7 & 70.7 & 86.5 & 71.3 \\
& ECLED       & \textbf{92.9} & 61.8 & \textbf{79.3} & 92.3 & \textbf{80.9} & \textbf{85.8} & \textbf{48.0} & \textbf{71.2} & \textbf{86.5} & \textbf{72.6} \\
\midrule
\multirow{6}{*}{Qwen3-VL-8B}
& Original    & 90.5 & 61.2 & 90.5 & 69.2 & 87.3 & 68.4 & 41.5 & 70.6 & 82.8 & 68.1 \\
& Text-side   & 91.8 & 63.6 & 91.4 & 73.1 & 88.5 & 68.9 & 45.5 & 71.9 & 83.3 & 69.5 \\
& Vision-side & 92.1 & 66.1 & 89.9 & 73.1 & 87.7 & 69.4 & 41.3 & 70.6 & 84.0 & 69.4 \\
& Joint       & 91.3 & 64.2 & 90.1 & 74.4 & 87.6 & 69.6 & 44.8 & 70.0 & 85.2 & 68.6 \\
& Routing     & 92.1 & 63.6 & 91.4 & 74.4 & 88.6 & 69.4 & 45.5 & 71.9 & 85.2 & 69.8 \\
& ECLED       & \textbf{96.6} & \textbf{80.0} & \textbf{93.2} & \textbf{97.4} & \textbf{92.9} & \textbf{79.1} & \textbf{55.8} & \textbf{73.5} & \textbf{89.6} & \textbf{74.2} \\
\midrule
\multirow{6}{*}{InternVL3.5-8B}
& Original    & 85.2 & 80.0 & 92.7 & 94.9 & 90.3 & 89.9 & 71.1 & 80.0 & 93.5 & 82.1 \\
& Text-side   & 86.3 & 80.0 & 93.5 & 97.4 & 91.2 & 89.9 & 72.4 & 80.0 & 92.1 & 82.2 \\
& Vision-side & 86.0 & 81.2 & 94.1 & 97.4 & 91.7 & 90.0 & 70.6 & 80.1 & 93.5 & 82.2 \\
& Joint       & 85.8 & 82.4 & 93.5 & 97.4 & 91.3 & 89.0 & 72.0 & 79.9 & 94.0 & 82.2 \\
& Routing     & 86.0 & 80.0 & 93.5 & 97.4 & 91.1 & 90.0 & 72.4 & 80.0 & 94.0 & 82.4 \\
& ECLED       & \textbf{91.3} & \textbf{84.2} & \textbf{94.3} & \textbf{98.7} & \textbf{93.1} & \textbf{91.2} & \textbf{75.3} & \textbf{80.9} & 93.5 & \textbf{83.5} \\
\bottomrule
\end{tabular}%
}
\end{table*}

\begin{table*}[t]
\centering
\small
\setlength{\tabcolsep}{4pt}
\renewcommand{\arraystretch}{0.95}
\caption{Open-ended cross-MLLM results on MIMIC-CXR-pairs. Lower CHAIR is better; higher values are better for others.}
\label{tab:app_open_cross_mllm_main}
\begin{tabular}{llccccc}
\toprule
\textbf{MLLM}
& \textbf{Mitigation}
& \textbf{CHAIR}$\downarrow$
& \textbf{CheXbert}$\uparrow$
& \textbf{RadGraph}$\uparrow$
& \textbf{RaTEScore}$\uparrow$
& \textbf{Recall}$\uparrow$ \\
\midrule
\multirow{5}{*}{LLaVA-Med-1.5-7B}
& Original    & 19.74 & 18.44 & 4.96 & 39.47 & 13.27 \\
& Text-side   & 17.54 & 18.87 & 6.15 & \textbf{44.18} & \textbf{13.59} \\
& Vision-side & 12.76 & \textbf{19.12} & 6.40 & 44.08 & 8.08 \\
& Joint       & 17.47 & 19.05 & 6.29 & 43.88 & 11.82 \\
& ECLED       & \textbf{11.49} & 18.10 & \textbf{8.23} & 44.07 & 12.24 \\
\midrule
\multirow{5}{*}{Qwen3-VL-8B}
& Original    & 12.78 & 23.65 & 8.65 & 50.88 & 38.78 \\
& Text-side   & 12.50 & 22.07 & 8.84 & \textbf{50.98} & \textbf{39.20} \\
& Vision-side & 11.60 & 23.08 & 8.66 & 50.82 & 35.54 \\
& Joint       & 11.31 & 24.09 & 8.95 & 49.95 & 37.50 \\
& ECLED       & \textbf{11.02} & \textbf{24.11} & \textbf{9.38} & 50.45 & 36.56 \\
\midrule
\multirow{5}{*}{InternVL3.5-8B}
& Original    & 9.78 & 27.35 & 12.63 & 51.08 & 38.35 \\
& Text-side   & 9.15 & 27.34 & 12.43 & 50.76 & 38.69 \\
& Vision-side & 8.48 & \textbf{33.34} & \textbf{16.01} & 52.36 & 37.93 \\
& Joint       & 8.55 & 33.14 & 15.96 & \textbf{52.87} & 39.71 \\
& ECLED       & \textbf{8.45} & 32.63 & 14.70 & 52.17 & \textbf{39.97} \\
\bottomrule
\end{tabular}
\end{table*}

\end{document}